\documentclass{article}
\usepackage[preprint]{icwm}  
\usepackage{amsmath,amssymb}
\usepackage{graphicx}
\usepackage{booktabs}
\usepackage{microtype}
\usepackage{hyperref}
\title{Deletion Tuning for JEPA World Models: Subtractive Adaptation for Robot Control}

\author{%
  Jonathan Gallagher\\
  \textnormal{Department of Applied Mathematics, University of Waterloo}\\
  \textnormal{\texttt{jonathan.gallagher@uwaterloo.ca} \quad|\quad \href{https://jonathangallagher.ca}{\texttt{jonathangallagher.ca}}}
}

\begin{document}

\maketitle
\begin{abstract}
Generalist pretrained robot world models may fail zero-shot when deployed under new camera viewpoints, lighting conditions, or visual settings. Existing remedies are largely additive, with Full Fine-Tuning (FFT) and Low-Rank Adaptation (LoRA) leveraging direct perturbations to model weights, sometimes inadvertently corrupting physical priors valuable to source-domain task performance. We ask whether large world models truly lack the representations necessary to accomplish downstream tasks, or whether potentially reusable dynamics are merely obfuscated by interfering circuits. We apply \emph{Deletion Tuning} to pretrained RoboJEPA predictors ($300\text{M}$--$4\text{B}$), learning only elementwise binary masks $\{0,1\}$ over MLP up-projections; changing none of the pretrained weights. Purely subtractive adaptation exhibits a clear scaling law: as model size grows, held-out adaptation performance converges to FFT while the fraction of MLP up-projection weights deleted decays monotonically. At $4\text{B}$, deleting $<1\%$ of total weights attains $96.7\%$--$98.5\%$ of the FFT improvement across held-out LIBERO test splits, while requiring only a $29.1$--$41.2\,\text{MiB}$ compressed binary mask at inference and matching FFT within $\pm 1.0\,\text{cm}$ in closed-loop MuJoCo rollouts. At $4\text{B}$, Deletion Tuning alone incurs $5.5\times$ less source-domain (DROID-100) forgetting than FFT and $3.3\times$ less than parameter-matched LoRA ($r{=}16$, single-seed), while reducing $3.75\,\text{s}$ ($15$-step) target-domain rollout error by $14.0\%$ relative to $4\text{B}$ FFT. We note that deletions concentrate in the final third of predictor blocks, and that independent seeds converge on overlapping deleted subnetworks ($12.2$--$12.7\times$ random chance).

\end{abstract}
\vspace{6pt}

\section{Introduction}\label{sec:intro}

Action-conditioned latent world models have so far been a fruitful direction of inquiry in the pursuit of developing robust foundation models for physical intelligence \citep{robojepa2026,assran2025vjepa2}, particularly when pretrained on large robot datasets like DROID \citep{khazatsky2024droid}, and coupled with generalist visuomotor policies \citep{kim2024openvla,black2024pi0}.  By forecasting future world states in terms of learned latent representations conditioned both on proprioceptive states and candidate controls, latent world models enable planning within a compact, feature rich latent-dynamics space\citep{hafner2019planet}. This enables the use of sampling-based Model Predictive Control (MPC) to choose actions without the need to contrive a task-specific reward function\citep{ebert2018visual,assran2025vjepa2}. Yet, even multi-billion parameter world models degrade sharply  when deployed in unseen downstream environments subject to changes in camera viewpoint, workspace geometry, or lighting.

Existing  task-adaptation strategies like Full Fine-Tuning (FFT) or Low-Rank Adaptation (LoRA)  rely strictly on \emph{additive} weight updates $\theta = \theta_0 + \Delta\theta$ \citep{hu2022lora,liu2024tail}. For a continuous world model this is costly in a way which is distinct from single-step tasks, as we operate autoregressively within its latent state space during multi-step rollouts ($H > 1$). Additive weight updates perturb the underlying latent vector field, which may inadvertently erode valuable representations of both transferable and generalizable dynamics, potentially eroding performance on the original task even while improving current task performance \citep{biderman2024lora}. We consider RoboJEPA model scales ranging from $300\text{M}$ to $4\text{B}$ parameters each trained on the DROID dataset, which we fine-tune on a series of simulated LIBERO tasks, changing not only the environment, but also camera position and lighting. Across all scales, both FFT and LoRA (even when parameter-matched) suffer from catastrophic forgetting, incurring substantial source-domain drift when evaluated on DROID-100, displaying substantially degraded performance on extended $15$-step ($3.75\,\text{s}$) autoregressive rollouts.

\begin{figure*}[t]
  \centering
  \includegraphics[width=\textwidth]{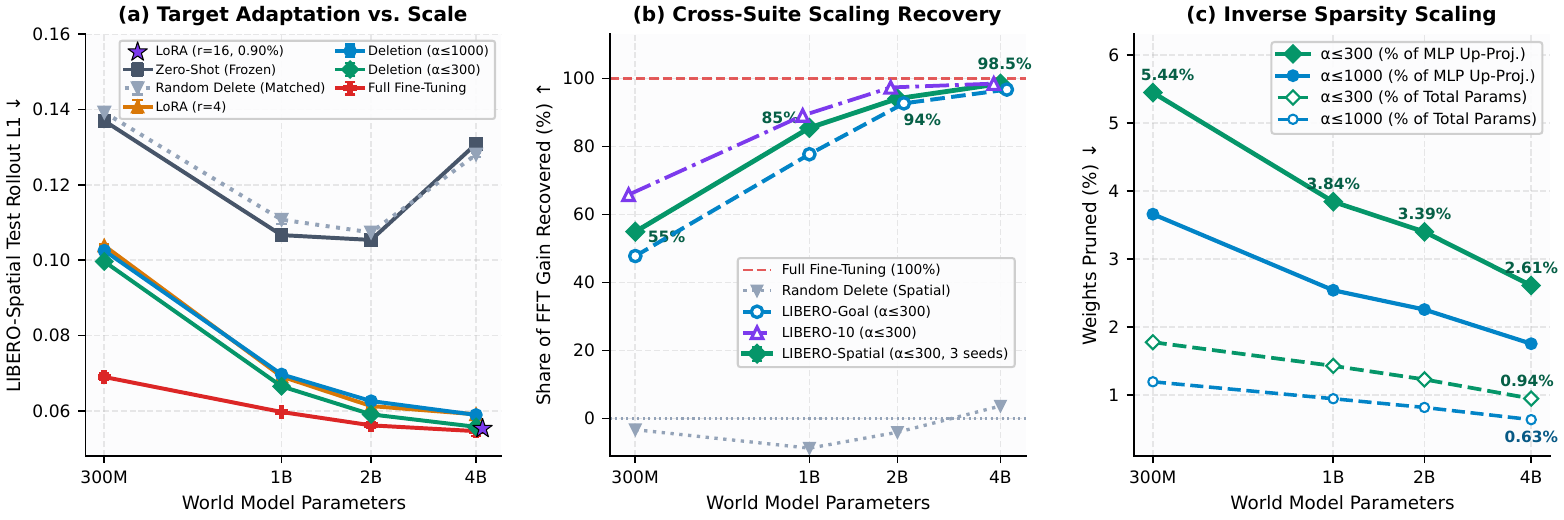}
  \caption{\textbf{Cross-scale transfer and inverse sparsity ($300\text{M} \to 4\text{B}$).} Deletion Tuning converges to full fine-tuning with scale while deleting less.
(a) Held-out 2-step rollout L1 on LIBERO-SPATIAL: Deletion closes the Zero-Shot-to-FFT gap as the predictor grows and matches parameter-matched LoRA (r=16) at 4B. (b) Share of the Zero-Shot-to-FFT gain recovered on three LIBERO suites; random masks of matched size recover essentially none. (c) Under fixed hyperparameters, larger predictors delete a smaller fraction of weights}
  \label{fig:scaling}
\end{figure*}

From these observations we pen our central question: \emph{Do large pretrained predictors truly lack transferable representations of domain physics, or are generalizable dynamics simply obscured by interference from task specific neural circuits?} Recently, \citet{lu2026deletion} demonstrated within an LLM post-training setting that \emph{Deletion Tuning}, adapting a pretrained network solely by zeroing a sparse subset of weights, matched full fine-tuning with minimal forgetting. Building on their formulation and existing work in subnetwork selection \citep{frankle2019lottery,ramanujan2020hidden,zhao2020masking}, we study whether binary masking alone can resolve the apparent trade-off between new task adaptation and previous task forgetting in continuous world models for robot manipulation tasks. We leave every weight untouched, and deploy only learned binary masks ($\theta_0 \odot M$, $M \in \{0,1\}^d$) applied exclusively to MLP up-projections initialized from Wanda saliency\citep{sun2024wanda}. Across four model scales (300M-4B) we establish four findings:
\begin{enumerate}
    \item \textbf{Cross-domain adaptation without additive weight updates.} Deleting only $0.94\%$ of RoboJEPA-4B weights on average across $3$ seeds (applying only a $41.2\,\text{MiB}$ compressed mask) achieves $98.5\%$ of the Zero-Shot to FFT performance gain on held-out LIBERO-Spatial test rollouts, along with $96.7\%$ on LIBERO-Goal and $98.5\%$ on LIBERO-10, while shrinking the remaining L1 gap to FFT by $26.8\times$ at $4\text{B}$. Using the same hyperparameters ($\text{LR}{=}2\times 10^{-3}$), $3$-seed mean pruning drops monotonically as model size grows from $300\text{M}$ to $4\text{B}$, falling from $1.77\%$ to $0.94\%$ of total parameters and from $5.44\%$ to $2.61\%$ of MLP up-projections (Figure~\ref{fig:scaling}).
    \item \textbf{Multi-step rollout stability and source-domain retention.} At $4\text{B}$, Deletion Tuning ($\alpha \le 300$, $3$-seed mean) reduces DROID-100 forgetting by $5.5\times$ vs.\ FFT and $3.3\times$ vs.\ the best parameter-matched LoRA ($r{=}16$), with fast hardening ($\alpha \le 1000$) extending these reductions to $8.1\times$ and $4.8\times$, respectively, doing so while \emph{beating} $4\text{B}$ FFT by $14.0\%$ ($3$-seed mean) and beating all LoRA ranks ($r \in \{4,16,64\}$) on $3.75\,\text{s}$ ($15$-step) open loop LIBERO rollouts (Figures~\ref{fig:forgetting}--\ref{fig:rollouts}).
    \item \textbf{Depth-localized pruning and multi-seed convergence across scales.} Across varying numbers of Transformer blocks ($24$--$52$), we observe that Deletion Tuning only lightly prunes earlier blocks, removing $1.5\%$--$1.8\%$ of MLP up-projections at $4\text{B}$, and instead concentrates its effort in the final third, deleting $1.55\times$ the model mean at $4\text{B}$ under $\alpha \le 300$, peaking at $1.90\times$ and averaging $1.17$--$1.30\times$ across scales under $\alpha \le 1000$ (Figure~\ref{fig:depth_control}a), with independent $4\text{B}$ seeds converging on overlapping late-block subnetworks at $12.2$--$12.7\times$ random chance (Appendix Figure~\ref{fig:mask_overlap}).
    \item \textbf{Closed-loop MPC parity with zero inference overhead.} Across $30$ paired closed-loop MuJoCo CEM reach episodes from a $16.2\,\text{cm}$ start (Figure~\ref{fig:depth_control}c, Table~\ref{tab:control}), $4\text{B}$ Deletion Tuning reduces reach error from $20.57\,\text{cm}$ (Zero-Shot) to $5.13$--$5.34\,\text{cm}$, matching $4\text{B}$ FFT ($4.96\,\text{cm}$) while adding zero inference overhead and requiring only a $33.0$--$40.8\,\text{MiB}$ mask per task on \textsc{LIBERO-Spatial} ($176$--$218\times$ smaller than FFT).
\end{enumerate}

\section{Method}\label{sec:method}

\subsection{Action-Conditioned Latent World Model}\label{sec:world_model}

We build upon the RoboJEPA family of action-conditioned latent world models \citep{robojepa2026} at four scales ranging from $300 \text{M}$ to $4\text{B}$ parameters (Table~\ref{tab:arch}, Appendix ~\ref{app:full_tables} ). A frozen V-JEPA 2.1 ViT-G/384 backbone encodes each $240 \times 320$ RGB frame $o_t$  \citep{assran2025vjepa2,murlabadia2026vjepa2_1} to  a $15\times20$ spatial grid  composed of 300 layer-normalized tokens.

A causal spatiotemporal Transformer $P_\theta$ takes latent state $h_t$, a $7$-DoF proprioceptive state $s_t \in \mathbb{R}^7$ and relative $7$-DoF action $a_t \in \mathbb{R}^7$ (sampled at 4 Hz in \textsc{LIBERO}) as input and predicts the next latent $\hat{h}_{t+1}$. The MLP up-projections, the only weights subject to our mask, amount to roughly one third of each predictor's total parameter count (Table\ref{tab:arch}).

\subsection{Teacher-Forced and Multi-Step Rollout Objective}\label{sec:objective}

On $T{=}8$ frame clips $(h_{1:T}, s_{1:T}, a_{1:T-1})$, we minimize teacher-forced single-step error plus $K{=}2$-step ($0.5\,\text{s at } 4 \text{Hz}$) autoregressive rollout error within the normalized latent space:
\begin{equation}\label{eq:pred_loss}
\mathcal{L}_{\mathrm{pred}}(\theta)
= \underbrace{\frac{1}{T-1}\sum_{t=2}^{T} \big\| \hat{h}^{\mathrm{TF}}_{t} - h_t \big\|_1}_{\mathcal{L}_{\mathrm{TF}}}
+ \underbrace{\frac{1}{K}\sum_{k=1}^{K} \big\| \hat{h}^{\mathrm{AR}}_{1+k} - h_{1+k} \big\|_1}_{\mathcal{L}_{\mathrm{AR}}},
\end{equation}
where $\|\cdot\|_1$ denotes elementwise mean absolute error across the $300 \times 1664$ token grid, $\hat h^{\text{TF}}$ is predicted from ground-truth observations, and $\hat h^{\text{AR}}$ is an autoregressive rollout based on the model's own predictions, penalizing self-compounding drift during training.

\subsection{Differentiable Deletion Tuning for World Models}\label{sec:deletion}

Adapting \citet{lu2026deletion} we begin by freezing every parameter of the predictor $P_{\theta_0}$ and learn elementwise binary masks exclusively over the MLP up-projection matrices $W_0^{(\ell)} \in \mathbb{R}^{4d \times d}$ ($\ell = 1,\dots,L$), whilst leaving biases, attention, normalization, and down-projection weights entirely untouched.

\paragraph{Mask Initialization.}
Each mask is parameterized by one FP32 gate logit per weight, $G^{(\ell)}_{ij}$. A weight is active when $G^{(\ell)}_{ij} > 0$ and masked otherwise. Logits are initially drawn from $G^{(\ell)} \sim \mathcal{N}(0, \sigma_g^2)$ with $\sigma_g = 0.01$. To further inform our initialization we compute Wanda saliency where $\|X_j^{(\ell)}\|_2$ is the $\ell_2$ norm of the $j\text{-th}$ input channel over 64 training clips \citep{sun2024wanda}:
\begin{equation}\label{eq:wanda}
S_{ij}^{(\ell)} = \big|W_{0,ij}^{(\ell)}\big| \cdot \big\|X_j^{(\ell)}\big\|_2.
\end{equation}
The lowest-scoring $p_{\mathrm{init}} = 1/2048$ of weights are shifted down by $3$ standard deviations, and all other logits are shifted up by the same amount. In total, $\approx 0.184\%$ of up-projection weights are masked at initialization, or equivalently $\approx 0.066\%$ of all parameters in the $4$B model start masked.
\paragraph{Sharpness Annealing and Energy-Retention Prior.}
Training employs annealed sigmoid gates over $N=2000$ steps, while inference uses exact binary thresholds:
\begin{equation}\label{eq:mask_anneal}
\begin{aligned}
M_{\mathrm{soft}}^{(\ell)}(G^{(\ell)}, n) &= \sigma\!\big(\alpha(n)\, G^{(\ell)}\big), \\
\alpha(n) &= \alpha_0 + (\alpha_1 - \alpha_0)\,\min(n/N,\, 1),
\end{aligned}
\end{equation}
giving $W_{\mathrm{eff}}^{(\ell)} = W_0^{(\ell)} \odot M_{\mathrm{soft}}^{(\ell)}$ during optimization. $\alpha$ controls how quickly gates harden. A gentle hardening schedule ($\alpha: 100 \to 300$) is our primary method, a faster schedule ($\alpha: 100 \to 1000$) remains as a higher-sparsity ablation. We retain the linearly decaying Frobenius energy prior of \citet{lu2026deletion} ($\lambda_{\mathrm{reg}} = 10^{-5}$):
\begin{equation}\label{eq:total_obj}
\begin{aligned}
\mathcal{L}_{\mathrm{del}}(G, n)
&= \mathcal{L}_{\mathrm{pred}}\!\big(W_0 \odot M_{\mathrm{soft}}(G, n)\big) \\
&\;-\lambda_{\mathrm{reg}}\!\left(1-\frac{n}{N}\right)\!\sum_{\ell=1}^{L}\!\big\|W_0^{(\ell)}\!\odot M_{\mathrm{soft}}^{(\ell)}(G^{(\ell)},n)\big\|_F^2.
\end{aligned}
\end{equation}
This prior encourages weight retention early on and decays to zero by step $N$. At inference, hard masks $M^{(\ell)} = \mathbf{1}[G^{(\ell)} > 0]$ fold into $W_0$ with zero extra FLOPs, and compression shrinks the $162.5\,\text{MiB}$ raw mask to $33.0$--$41.2\,\text{MiB}$ on \textsc{LIBERO-Spatial} at $4\text{B}$. By using a backward pass that recomputes gate activations instead of caching them we fit our 4B model on a single 40 GB A100.

\subsection{Closed-Loop CEM Visual MPC}\label{sec:mpc}

For physical control evaluation in the MuJoCo-based \citep{todorov2012mujoco} LIBERO, we plan entirely in latent space \citep{ebert2018visual,hafner2019planet}. A frozen V-JEPA 2.1 encoder maps both current and subgoal states to corresponding latents \((h_t,h_g)\). The cross-entropy method (CEM) samples single steps ($H=1$) taken inside of a 4-DoF space $a = (\Delta x, \Delta y, \Delta z, \Delta g)$: end-effector translation plus gripper, with wrist rotation fixed at zero for consistency with how real-world FRANKA experiments were performed in RoboJEPA \citep{robojepa2026}. During each CEM iteration $S$ candidate actions are sampled, with the corresponding next latent $\hat{h}_{t+1} = P_\theta(h_t, s_t, a)$ predicted for each. The 10 actions with the lowest cost ($\|\hat{h}_{t+1} - h_g\|_1$) refit the sampling distribution. Selected actions are executed and planning begins again from the new observation. We evaluate short-horizon reaching (5 iterations of 200 samples) and multi-subgoal pick-and-place (8 iterations of 400 samples).
\section{Experimental Setup and Scaling Laws}\label{sec:experiments}

\subsection{Benchmarks, Baselines, and Protocol}\label{sec:setup}

\begin{figure}[t]
  \centering
  \includegraphics[width=\columnwidth]{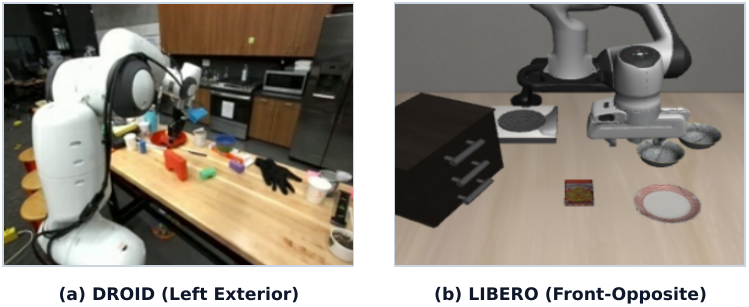}
  \caption{\textbf{Source vs.\ target camera and domain shift ($240 \times 320$ encoder input).} \textbf{(a)}~Pretrained real-world \textsc{DROID} primary left exterior camera (over-the-shoulder viewpoint, Robotiq gripper). \textbf{(b)}~Downstream simulated \textsc{LIBERO} front-opposite camera facing the Franka base under the same primary view embedding.}
  \label{fig:camera_shift}
\end{figure}

\paragraph{Domains and Disjoint Splits.}
Each model begins from a RoboJEPA predictor \citep{robojepa2026} pretrained on multi-embodiment data including \textsc{DROID} \citep{khazatsky2024droid}. We adapt models across \textsc{LIBERO} using \textsc{LIBERO-Spatial} as our primary benchmark across all four model scales, using \textsc{LIBERO-GOAL} and \textsc{LIBERO-10} to validate the generalizability of our findings.  Each \textsc{LIBERO} suite's $10 \times 50$ demonstrations are split per task into strictly disjoint $40/5/5$ training ($1$--$40$), development ($41$--$45$, used solely for learning-rate selection), and test ($46$--$50$) sets. Our split yields $136/145/323$ $8$-frame test clips (\textsc{Spatial/Goal/10}) alongside $147/160/160$ longer $16$-frame test clips, all subsampled from $20\,\text{Hz}$ simulation to $4\,\text{Hz}$. Source-domain retention is tested on \textsc{DROID-100}, using $40$ public DROID trajectories as observed from the primary left exterior camera (Figure~\ref{fig:camera_shift}). Each DROID trajectory is subsampled from $15\,\text{Hz}$ to $1.25\,\text{Hz}$, matching RoboJEPA's native \textsc{DROID} pretraining cadence, yielding $106$ non-overlapping $8$-frame clips and $112$ $16$-frame rollout clips. 

\paragraph{Baselines, Compute, and Optimization.}
Across RoboJEPA-$300\text{M}$ to $4\text{B}$ (Table~\ref{tab:arch}), we evaluate:

\begin{itemize}
\item[(i)]~\textbf{Zero-Shot} (frozen $P_{\theta_0}$); 

\item[(ii)]~\textbf{Wanda Init (Step-$0$)} (unoptimized step-$0$ mask, $\approx 0.066\%$ of total parameters at $4\text{B}$, evaluated as an open-loop negative control in Section~\ref{sec:controls}); 

\item[(iii)]~\textbf{Random Delete}, frozen random masks matching exact per-layer deletion counts; 

\item[(iv)]~\textbf{GQA-aware LoRA} \citep{hu2022lora} across all attention and MLP linear layers (scaling $2$) at $r{=}4$ across all scales and additionally across $r \in \{16, 64\}$ at $4\text{B}$;

\item[(v)] and~\textbf{Full Fine-Tuning (FFT)}.

\end{itemize}

At 4B, LoRA with $r{=}16$ updates approximately $0.90\%$ of weights, almost matching the deleted count for $\alpha \le 300$. All runs are trained via AdamW for $N{=}2{,}000$ constant-LR steps at effective batch size $4$ with random seeds permuting the order in which clips are seen. Weight decay is set to $0.0$ on adapters and \ $0.04$ on FFT. Learning rates are determined using a $400$-step development sweep. At $4\text{B}$, single-A100-40GB Deletion requires $3.56$ GPU-h, using fewer GPU-hours than LoRA $r{=}16$ at $3.65$ GPU-h and $2$-GPU BF16 FFT at $4.50$ GPU-h.  \textsc{Spatial} results report means and $[\min, \max]$ ranges (Table~\ref{tab:main_scaling_full}) across $3$ random seeds, while ablations and secondary suites each use a single fixed seed (denoted with $^\dagger$).

\begin{table*}[t]
\centering
\caption{\textbf{Main results across scales ($300\text{M} \to 4\text{B}$) on three \textsc{LIBERO} suites.} All entries are latent L1 $\times 10^{-2}$: $2$-step ($0.5\,\text{s}$) held-out test error, change in $2$-step ($1.6\,\text{s}$) \textsc{DROID-100} error relative to Zero-Shot (Zero-Shot row, in italics: its absolute error), and $15$-step ($3.75\,\text{s}$) \textsc{LIBERO} rollout error ($147/160/160$ clips on \textsc{Spatial/Goal/10}). \textsc{Spatial}: means of $3$ seeds ($^\dagger$single seed); \textsc{Goal} and \textsc{LIBERO-10}: single seed, $\alpha \le 300$. Among adapted models per scale, \textbf{bold} marks overall best and \underline{underline} marks best primary PEFT method. Further metrics, budgets, and per-seed ranges: Tables~\ref{tab:app_metrics}--\ref{tab:app_seeds}.}
\label{tab:main_scaling}\label{tab:cross_suite}
\small
\setlength{\tabcolsep}{2.6pt}
\resizebox{\textwidth}{!}{%
\begin{tabular}{@{}l cccc @{\hskip 9pt} cccc @{\hskip 9pt} cccc@{}}
\toprule
 & \multicolumn{4}{c}{\textbf{Test L1 ($2$-step) $\downarrow$}} & \multicolumn{4}{c}{\textbf{\textsc{DROID-100} $\Delta$ $\downarrow$}} & \multicolumn{4}{c}{\textbf{$15$-step rollout L1 $\downarrow$}} \\
\cmidrule(r){2-5}\cmidrule(r){6-9}\cmidrule{10-13}
\textbf{Method} & 300M & 1B & 2B & 4B & 300M & 1B & 2B & 4B & 300M & 1B & 2B & 4B \\
\midrule
\multicolumn{13}{@{}l}{\textbf{\textsc{LIBERO-Spatial}} ($136$ test clips)} \\
\midrule
Zero-Shot & $13.70$ & $10.67$ & $10.54$ & $13.09$ & \textit{17.02} & \textit{14.85} & \textit{14.58} & \textit{13.93} & $24.91$ & $23.61$ & $23.99$ & $31.73$ \\
Random Delete & $13.93$ & $11.08$ & $10.74$ & $12.81$ & $+0.43$ & $+0.31$ & $+0.20$ & $+0.13$ & $27.86$ & $26.30$ & $25.09$ & $29.83$ \\
\midrule
LoRA $r{=}4$ & $10.38$ & $6.91$ & $6.12$ & $5.90$ & $+2.88$ & $+1.86$ & $+1.46$ & $+2.79$ & $17.04$ & $13.08$ & $12.30$ & $12.53$ \\
LoRA $r{=}16^\dagger$ & --- & --- & --- & \underline{$5.53$} & --- & --- & --- & $+2.41$ & --- & --- & --- & $10.95$ \\
LoRA $r{=}64^\dagger$ & --- & --- & --- & $\mathbf{5.36}$ & --- & --- & --- & $+2.46$ & --- & --- & --- & $11.96$ \\
Full Fine-Tuning & $\mathbf{6.90}$ & $\mathbf{5.97}$ & $\mathbf{5.61}$ & $5.46$ & $+10.71$ & $+2.15$ & $+3.94$ & $+4.06$ & $\mathbf{13.97}$ & $11.67$ & $11.96$ & $11.96$ \\
\midrule
Deletion $\alpha{\le}1000^\dagger$ & $10.25$ & $6.97$ & $6.26$ & $5.89$ & $\mathbf{+0.96}$ & $\mathbf{+0.74}$ & $\mathbf{+0.64}$ & $\mathbf{+0.50}$ & $15.67$ & $12.74$ & $12.43$ & $11.44$ \\
\textbf{Deletion $\alpha{\le}300$} & \underline{$9.96$} & \underline{$6.65$} & \underline{$5.90$} & $5.57$ & \underline{$+1.24$} & \underline{$+1.07$} & \underline{$+0.89$} & \underline{$+0.74$} & \underline{$14.76$} & $\mathbf{11.46}$ & $\mathbf{11.19}$ & $\mathbf{10.29}$ \\
\midrule
\multicolumn{13}{@{}l}{\textbf{\textsc{LIBERO-Goal}} ($145$ test clips, single seed)} \\
\midrule
Zero-Shot & $12.25$ & $9.15$ & $9.01$ & $11.95$ & --- & --- & --- & --- & $21.04$ & $19.54$ & $20.49$ & $30.03$ \\
LoRA $r{=}4$ & $9.58$ & $6.18$ & $5.37$ & $5.15$ & $+3.03$ & $+1.82$ & $+1.33$ & $+1.67$ & $15.85$ & $12.08$ & $10.79$ & $10.06$ \\
Full Fine-Tuning & $\mathbf{5.80}$ & $\mathbf{5.07}$ & $\mathbf{4.91}$ & $\mathbf{4.70}$ & $+11.28$ & $+4.33$ & $+3.97$ & $+1.69$ & $\mathbf{11.55}$ & $\mathbf{9.68}$ & $10.72$ & $\mathbf{9.06}$ \\
\textbf{Deletion $\alpha{\le}300$} & \underline{$9.17$} & \underline{$5.98$} & \underline{$5.21$} & \underline{$4.94$} & $\mathbf{+0.84}$ & $\mathbf{+0.88}$ & $\mathbf{+0.77}$ & $\mathbf{+0.51}$ & \underline{$13.67$} & \underline{$10.64$} & $\mathbf{10.18}$ & \underline{$9.17$} \\
\midrule
\multicolumn{13}{@{}l}{\textbf{\textsc{LIBERO-10}} ($323$ test clips, single seed)} \\
\midrule
Zero-Shot & $15.74$ & $12.41$ & $12.28$ & $15.24$ & --- & --- & --- & --- & $25.05$ & $22.41$ & $23.15$ & $27.53$ \\
LoRA $r{=}4$ & $11.92$ & $9.26$ & $8.00$ & $7.56$ & $+1.41$ & $+2.51$ & $+1.12$ & $+1.37$ & $18.35$ & $17.34$ & $14.83$ & $13.59$ \\
Full Fine-Tuning & $\mathbf{9.39}$ & $\mathbf{7.95}$ & $\mathbf{7.52}$ & $\mathbf{7.09}$ & $+4.38$ & $+1.88$ & $+1.53$ & $+1.68$ & $\mathbf{16.34}$ & $14.59$ & $14.45$ & $12.60$ \\
\textbf{Deletion $\alpha{\le}300$} & \underline{$11.56$} & \underline{$8.44$} & \underline{$7.65$} & \underline{$7.21$} & $\mathbf{+0.80}$ & $\mathbf{+1.10}$ & $\mathbf{+0.52}$ & $\mathbf{+0.42}$ & \underline{$16.43$} & $\mathbf{13.89}$ & $\mathbf{13.45}$ & $\mathbf{12.14}$ \\
\bottomrule
\end{tabular}%
}
\end{table*}

\subsection{Scaling and Inverse Sparsity}\label{sec:scaling_law}

Figure~\ref{fig:scaling} and Table~\ref{tab:main_scaling} establish two coupled scaling laws across $300\text{M} \to 4\text{B}$ on \textsc{LIBERO-Spatial}:

    \paragraph{Monotonic Convergence to Full Fine-Tuning.}
    The share of the Zero-Shot-to-FFT
    gain recovered by Deletion ($\alpha \le 300$) climbs
    monotonically from $54.9\%$ at $300\text{M}$ to $98.5\%$
    at $4\text{B}$ (Figure~\ref{fig:scaling}b), ahead of LoRA (r=4) at every scale. This ratio depends on the Zero-Shot baseline, which worsens at 4B to even below a static copy baseline. We therefore also check the Zero-Shot-independent gap $\mathrm{L1}_{\text{Del}}
    - \mathrm{L1}_{\text{FFT}}$ shrinking $26.8\times$ from $300\text{M}$ to $4\text{B}$,
    where the per-seed range spans $[-0.0006, +0.0023]$.

\paragraph{Inverse Sparsity Under Fixed Hyperparameters.}
Every scale employed the exact same learning rate ($\text{LR}{=}2\times 10^{-3}$), yet the fraction of deleted weights decreases monotonically, falling from $1.77\%$ at $300\text{M}$ to $0.94\%$ at $4\text{B}$ (Figure~\ref{fig:scaling}c).The trend was observed in $400$-step sweeps of MLP up-projection sparsity from $300\text{M}$ to $4\text{B}$ at fixed $\text{LR}{=}5\times 10^{-4}$ (falling from $1.21\%$ to $0.56\%$) and $\text{LR}{=}2\times 10^{-3}$ (falling from $2.27\%$ to $1.35\%$), as well as under fast hardening ($\alpha \le 1000$), where up-projection sparsity drops from $3.66\%$ to $1.75\%$(Figure~\ref{fig:scaling}c) confirming this scaling law is not merely a consequence of a serendipitous choice of hyperparameters. Where \citet{lu2026deletion} observe nearly scale-invariant deletion sparsity, we observe a persistent and pronounced decrease in the fraction of weights deleted across visuomotor model scales.
\subsection{Cross-Suite Generalization}\label{sec:cross_suite}

Evaluating all four model scales on \textsc{LIBERO-Goal} and \textsc{LIBERO-10} (single-seed; Figure~\ref{fig:scaling}b, Table~\ref{tab:cross_suite}) confirms that observed scaling laws generalize across task families. On \textsc{LIBERO-Goal}, Deletion ($\alpha \le 300$) recovers $47.8\%$ to $96.7\%$ of FFT gain from $300\text{M}$ to $4\text{B}$, outperforming LoRA ($r{=}4$) while total sparsity drops monotonically (Table~\ref{tab:app_budgets}), experiencing $3.3$--$13.5\times$ less \textsc{DROID-100} forgetting than FFT, and beating FFT on $15$-step \textsc{LIBERO} rollouts at $2\text{B}$ while closely matching it at $4\text{B}$ (Table~\ref{tab:cross_suite}). On long-horizon \textsc{LIBERO-10}, Deletion ($\alpha \le 300$) recovers $65.8\%$ to $98.5\%$ of FFT gain, outperforms LoRA $r{=}4$ with $1.7$--$5.5\times$ less forgetting than FFT ($4.0\times$ less at $4\text{B}$), and outperforms FFT on $15$-step \textsc{LIBERO} rollouts across $1\text{B}$--$4\text{B}$ (Table~\ref{tab:cross_suite}). Across \textsc{LIBERO-10}, MLP up-projection sparsity decays monotonically (Table~\ref{tab:app_budgets}).

\section{Subtractive vs.\ Additive Adaptation: Forgetting and Rollout Drift}\label{sec:forgetting}

\begin{figure*}[t]
  \centering
  \includegraphics[width=\textwidth]{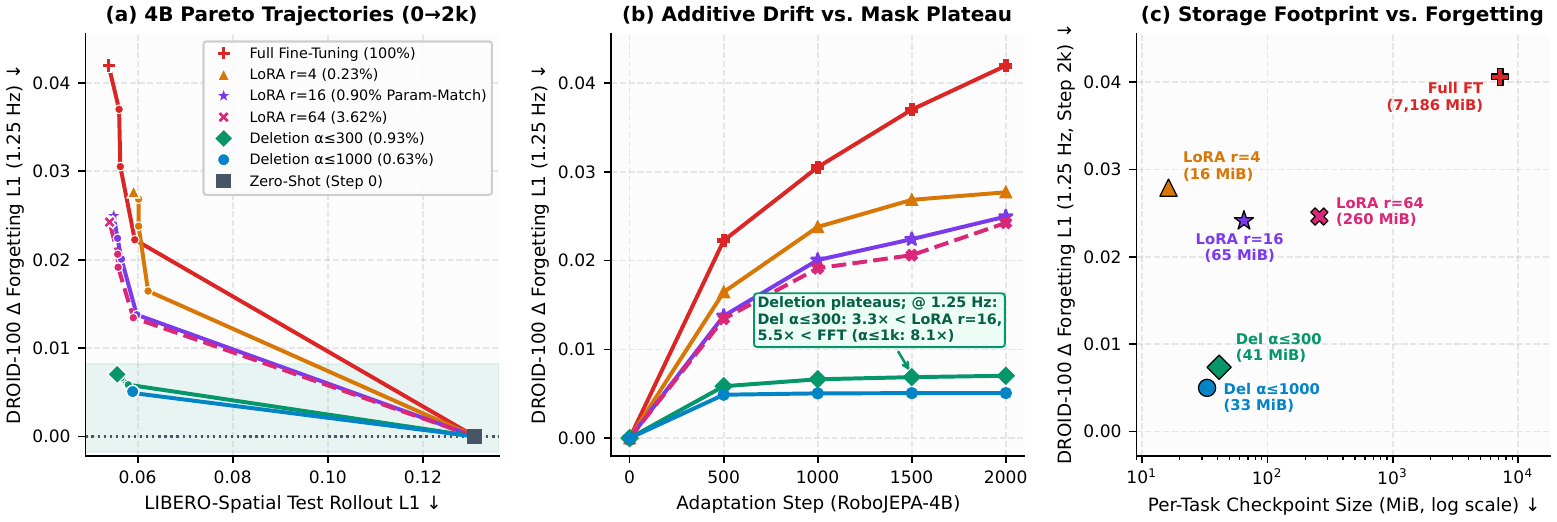}
  \caption{\textbf{Subtractive Deletion Tuning vs.\ Additive LoRA Scaling ($r \in \{4, 16, 64\}$) on \textsc{RoboJEPA-4B}.}
  \textbf{(a)}~Target error vs.\ source forgetting along each single-seed diagnostic training trajectory, logged every $500$ steps.
  \textbf{(b)}~Forgetting vs.\ adaptation step on the same trajectories. Additive models continue drifting where Deletion plateaus once gates harden.
  \textbf{(c)}~Final Table~\ref{tab:main_scaling} forgetting ($3$-seed means for $\alpha{\le}300$, LoRA~$r{=}4$, and FFT; single-seed values for the ablations) vs.\ per-task checkpoint size.}
  \label{fig:forgetting}
\end{figure*}

We examine how source-domain forgetting and multi-step rollout drift behave under binary weight deletion versus additive LoRA scaling ($r \in \{4, 16, 64\}$) on \textsc{RoboJEPA-4B} and $15$-step autoregressive rollouts across all scales.

\subsection{Parameter Count Does Not Explain Forgetting}\label{sec:lora_scaling}

To isolate whether Deletion's retention is merely a consequence of touching fewer weights, we perform a controlled single-seed rank study on \textsc{RoboJEPA-4B}. Figure~\ref{fig:forgetting} highlights three key points:
\begin{itemize}
  \item \textbf{Matched adapted modification count does not equalize forgetting.} At step $2{,}000$, Deletion $(\alpha \le 300)$ matches the performance of parameter-matched LoRA~$r{=}16$ on \textsc{LIBERO-Spatial} test L1, but LoRA~$r{=}16$ incurs $3.5\times$ higher forgetting than single-seed Deletion ($3.3\times$ vs.\ the $3$-seed mean in Table~\ref{tab:main_scaling}) and $4.8\times$ higher than fast-hardening Deletion~$\alpha \le 1000$, which prunes only $0.63\%$ of weights.
  \item \textbf{Higher LoRA rank fails to protect source-domain dynamics.} Scaling rank $16\times$ from $r{=}4$ ($0.23\%$ of weights) to $r{=}64$ ($3.62\%$) improves adaptation but DROID forgetting stays more or less flat across all ranks, consistently remaining $3.5$--$3.9\times$ above single-seed Deletion~$\alpha \le 300$ and $4.8$--$5.3\times$ above Deletion~$\alpha \le 1000$ (Figure~\ref{fig:forgetting}a).
  \item \textbf{Early stopping does not close the additive drift gap.} From step $500$ to $2{,}000$, DROID forgetting nearly doubles across all LoRA ranks and FFT (Figure~\ref{fig:forgetting}b), whereas Deletion largely plateaus due to its hardening schedule. Consequently, even early-stopped LoRA~$r{=}16$ and $r{=}64$ at step $500$ already forget $2.6$--$2.7\times$ more than step-$2{,}000$ Deletion~$\alpha \le 1000$ while still showing worse adaptation to the new task (Figure~\ref{fig:forgetting}a).
\end{itemize}

\begin{figure*}[t]
  \centering
  \includegraphics[width=\textwidth]{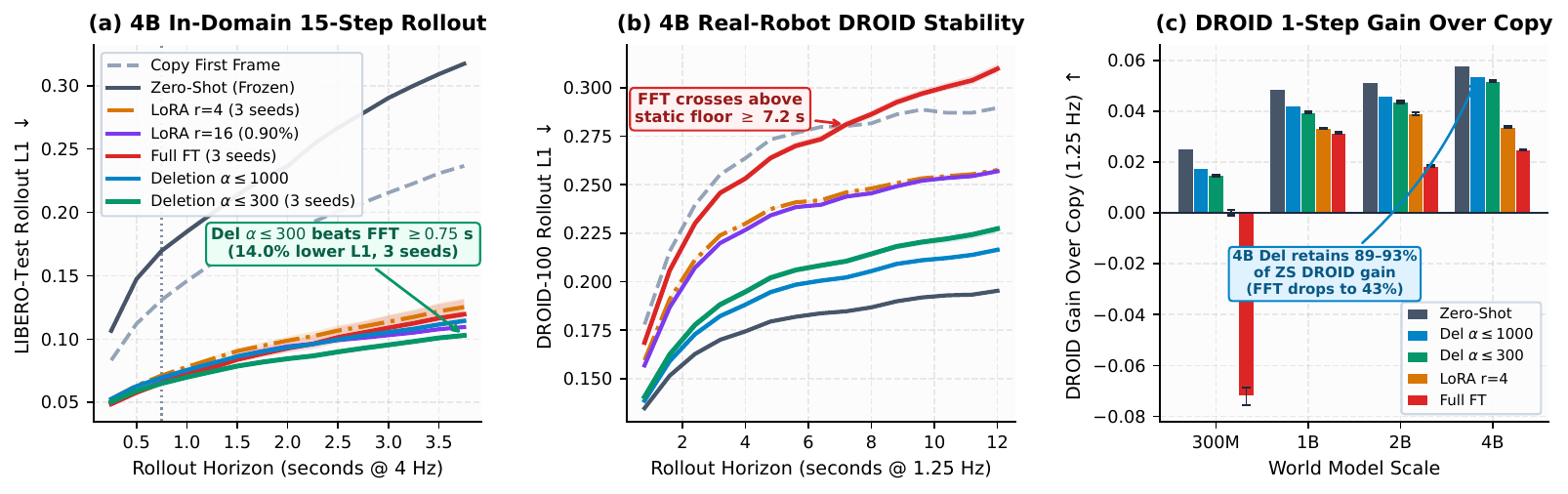}
  \caption{\textbf{15-Step ($3.75\,\text{s}$ LIBERO / $12.0\,\text{s}$ DROID) Action Conditioning.}
  \textbf{(a)}~Target domain at $4\text{B}$: Deletion overtakes FFT within the first second and ends below every LoRA rank (LoRA~$r{=}64$ omitted from plot; Table~\ref{tab:main_scaling}).
  \textbf{(b)}~Source domain at $4\text{B}$: FFT crosses above a static initial-frame copy ($h_0$) at step~$9$ ($7.2\,\text{s}$), while Deletion stays close to Zero-Shot.
  \textbf{(c)}~$1$-step teacher-forced \textsc{DROID-100} gain over a previous-frame copy ($\Delta_{\mathrm{copy}}$) (LoRA~$r{\in}\{16,64\}$ omitted).
  \label{fig:rollouts}}
\end{figure*}

\subsection{Multi-Step Rollout Stability and Action Conditioning}\label{sec:rollouts}

Evaluating only on short ($0.5\,\text{s}$) clips may understate compounding drift, leaving open the question of whether retaining pretrained dynamics may actually assist \emph{within the new target domain itself}. We test this hypothesis by rolling out each predictor autoregressively for $15$ steps ($3.75\,\text{s}$ at $4\,\text{Hz}$ on LIBERO; $12.0\,\text{s}$ at $1.25\,\text{Hz}$ on DROID) in both domains. Figure~\ref{fig:rollouts} establishes three results:
\begin{enumerate}
  \item \textbf{Deletion outperforms FFT in the target domain.} Although $4\mathrm{B}$ FFT starts slightly lower at step~$1$, FFT errors are amplified when rolled out autoregressively. Across $3$ seeds, Deletion overtakes FFT at every scale from $1\mathrm{B}$ to $4\mathrm{B}$. At $3.75\,\text{s}$ on $4\mathrm{B}$, Deletion reduces target rollout error by $14.0\%$ over FFT while outperforming all tested LoRA ranks (Figure~\ref{fig:rollouts}a).
  \item \textbf{FFT collapses in the source domain.} On \textsc{DROID-100}, $4\mathrm{B}$~FFT crosses above a static initial-frame copy by step~$9$ ($7.2\,\text{s}$) and degrades sharply thereafter. By contrast, $4\mathrm{B}$~Deletion stays well below the static-copy floor, while closely tracking Zero-Shot, with LoRA in the middle (Figure~\ref{fig:rollouts}b).
  \item \textbf{Action-conditioning retention.}
To rule out gains from merely static camera/appearance shift, we evaluate how much error changes in response to shuffled actions,
$\Delta_{\mathrm{act}} = \mathrm{L1}(\text{shuffled}) - \mathrm{L1}(\text{true})$,
and against a known previous-frame copy ($\hat{h}_t = h_{t-1}$),
$\Delta_{\mathrm{copy}} = \mathrm{L1}(\text{prev-frame copy}) - \mathrm{L1}(\text{true})$.
A model which was merely ignoring actions would score $\Delta_{\mathrm{act}} \approx 0$.
On \textsc{LIBERO-Spatial} test clips, on the contrary, $4\mathrm{B}$ Deletion~$\alpha \le 300$ raises
$\Delta_{\mathrm{act}}$ from $0.0094$ (Zero-Shot) to $0.0448$, matching FFT
($0.0456$) and LoRA~$r{=}16$ ($0.0436$), while Random Delete stays at $0.0091$.
On \textsc{DROID-100}, $4\mathrm{B}$ Deletion retains $89\%$--$93\%$ of Zero-Shot's
$\Delta_{\mathrm{copy}}$ ($95\%$--$96\%$ of $\Delta_{\mathrm{act}}$), vs.\ $58\%$--$65\%$ ($58\%$--$70\%$) for LoRA and $43\%$ ($53\%$)
for FFT (Figure~\ref{fig:rollouts}c).
\end{enumerate}

\section{Depth Localization and Closed-Loop Visual MPC}\label{sec:control}

\begin{figure*}[t]
  \centering
  \includegraphics[width=\textwidth]{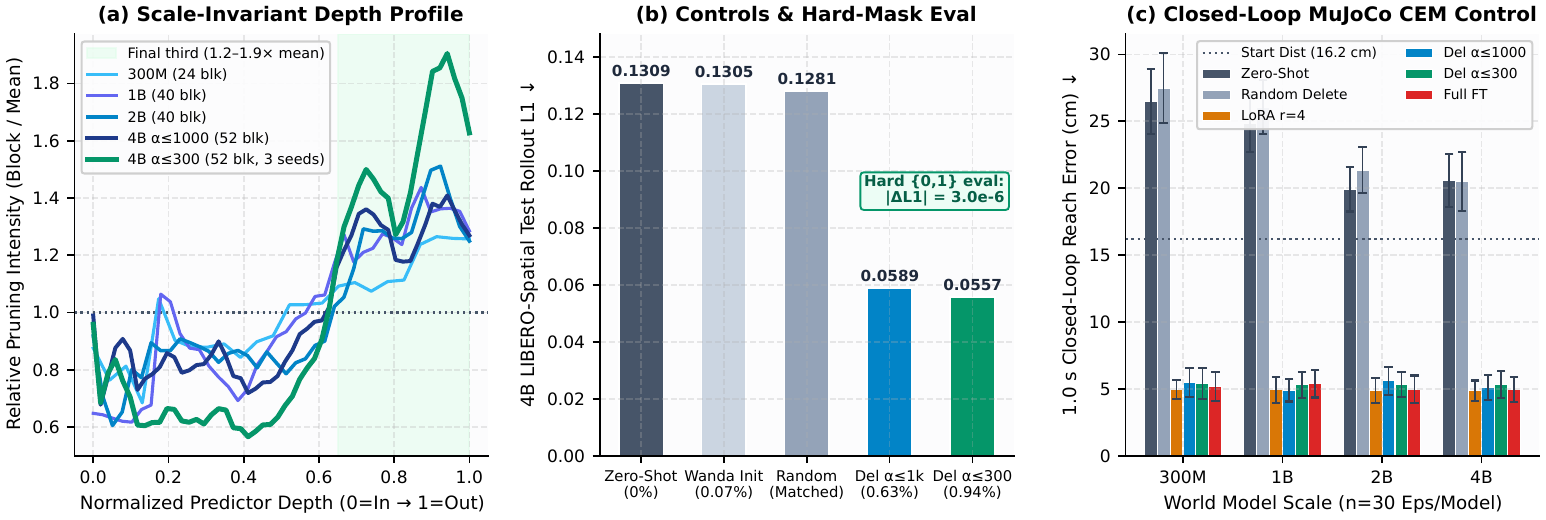}
  \caption{\textbf{Where deletion happens, a sanity check, and closed loop control.}
  \textbf{(a)} Per block pruning rate relative to each model's mean, measured against normalized depth. Deletion is concentrated in the final third across every scale.
  \textbf{(b)} Controls at 4B: the initial Wanda informed mask and a size-matched random mask stay at the Zero-Shot error.
  \textbf{(c)}~Closed-loop $1.0\,\text{s}$ MuJoCo CEM reach error ($\text{mean} \pm 1\,\text{SE}$ across $n{=}30$ paired episodes/model from a $16.2\,\text{cm}$ start; LoRA ranks $r \in \{16,64\}$ omitted).}
  \label{fig:depth_control}
\end{figure*}

We next consider the question of \emph{where} our learned masks choose to mask in terms of model depth, whether or not multiple seeds demonstrate convergence among the hard-masks, verify negative controls, and evaluate closed-loop visual MPC in MuJoCo.

\subsection{Deletions Concentrate in Later Blocks}\label{sec:depth_profile}

Figure~\ref{fig:depth_control}a plots per-block MLP up-projection masking rates normalized by the model mean across normalized depth, revealing a consistent profile across scales ($24$--$52$ Transformer blocks). The first two thirds of the blocks are masked lightly, below the model mean on average, with the majority of masking occurring in the final third. At $4\text{B}$, the final third averages $1.55\times$ the model mean, peaking at $1.90\times$ in Block~$48$. This is consistent with the hypothesis of shared early layer features between tasks, with later blocks driving adaptation.

\paragraph{Multi-Seed and Cross-Suite Mask Convergence.}
To test whether independent seeds converge, that is whether they identify and delete the same circuits rather than arbitrary redundant subsets, we compare the saved binary masks directly at $4\text{B}$ ($\alpha \le 300$; Appendix Figure~\ref{fig:mask_overlap}). Across the $3$ \textsc{LIBERO-Spatial} seeds, pairwise deleted-weight overlap ($|A \cap B|/\min(|A|,|B|)$) reaches $32.2\%$--$33.0\%$ ($12.2$--$12.7\times$ random chance). Crucially, seed agreement tracks the depth profile: per-block Jaccard similarity ($|A \cap B| / |A \cup B|$) increases $2.79\times$ from  early blocks to the final third, peaking at $40.6\%$ in Block~$48$, which is the exact block where pruning is most concentrated across all three \textsc{LIBERO} suites. When evaluated across distinct suites trained from independent seeds, deleted-weight overlap remains $5.3$--$6.4\times$ random chance.

\subsection{Binarization Convergence and Sanity Controls}\label{sec:controls}

Although training uses soft gates and inference uses hard thresholds, gates genuinely binarize by step~$2{,}000$, yielding a $3$-seed mean soft-vs.-hard evaluation gap of $|\Delta\mathrm{L1}| = 3.0 \times 10^{-6}$ at $4\text{B}$ (Figure~\ref{fig:depth_control}b). Our negative controls (Figure~\ref{fig:depth_control}b) confirm that learning our masks is what actually drives adaptation, and is not merely an artifact of deleting weights at random. At $4\mathrm{B}$, unoptimized \textbf{Wanda Init (Step-$0$)} and a matched \textbf{Random Delete} both remain at Zero-Shot open-loop error. Because Wanda Init deletes only $0.066\%$ of total parameters and leaves open-loop predictions virtually unchanged from Zero-Shot, it was evaluated solely as an open-loop control, whereas Random Delete was additionally evaluated in closed-loop MuJoCo reaching and fails identically to Zero-Shot ($20.50$ vs.\ $20.57\,\text{cm}$; Table~\ref{tab:control}).

\subsection{Closed-Loop MuJoCo CEM Control and Storage Footprint}\label{sec:cem_footprint}

Across $30$ paired $1.0\,\text{s}$ horizon-$1$ CEM reach episodes per model from a $16.2\,\text{cm}$ start (Figure~\ref{fig:depth_control}c, Table~\ref{tab:control}), Zero-Shot ($19.9$--$26.5\,\text{cm}$) and Random Delete ($20.5$--$27.5\,\text{cm}$) fail to approach targets, whereas adapted predictors on average reach $4.5$--$5.6\,\text{cm}$. Paired Two One-Sided Tests (TOST) within $\pm 1.0\,\text{cm}$ of $4\mathrm{B}$ FFT confirm equivalence for both $4\mathrm{B}$ Deletion schedules(Table~\ref{tab:control}). On multi-subgoal pick-and-place, Deletion ($\alpha{\le}1000$) tracks subgoals as accurately
as FFT: at $300\mathrm{M}$, full-episode error is $4.37$ vs.\ $4.42\,\text{cm}$
($p{=}0.93$), and its median approach and pre-grasp errors stay below $2\,\text{cm}$
at $300\mathrm{M}$ and $4\mathrm{B}$ ($n{=}19$).
Task completion is nonetheless low because gripper actuation follows a fixed-cadence schedule without jaw feedback. When deployed with arrival-aligned
grasp/release, qualitative rollouts are observed to complete the task. Finally, because the learned masks are able to be folded directly into $W_0$, they add no inference latency, while per-task compressed mask storage at $4\text{B}$ on \textsc{LIBERO-Spatial} is $33.0$--$41.2\,\text{MiB}$.

\begin{table}[t]
  \centering
  \caption{\textbf{\textsc{RoboJEPA-4B} Closed-Loop MuJoCo CEM Reach ($n{=}30$ paired episodes, single seed), Latency, and Footprint.} Mean $\pm$ SE reach error from $16.2\,\text{cm}$ start; \textbf{TOST} reports $\pm 1.0\,\text{cm}$ equivalence $p$-value vs.\ FFT ($p < 0.05$ confirms equivalence); \textbf{DROID $\Delta$} at $1.25\,\text{Hz}$ (single seed). Among adapted models, \textbf{bold} marks the best value in each column.}
  \label{tab:control}
  \small
  \setlength{\tabcolsep}{3.5pt}%
  \begin{tabular}{@{}lccccc@{}}
    \toprule
    \textbf{Method (\textsc{4B})} & \textbf{Reach (cm) $\downarrow$} & \textbf{TOST $\pm 1\text{cm}$} & \textbf{CEM s/Ep} & \textbf{DROID $\Delta$} & \textbf{Size (MiB)} \\
    \midrule
    Zero-Shot (Frozen) & $20.57 \pm 2.01$ & --- & $42.1$ & $0.0000$ & $0$ \\
    Random Delete ($0.63\%$) & $20.50 \pm 2.19$ & --- & $42.3$ & $+0.0008$ & $33.6$ \\
    \midrule
    LoRA ($r{=}4$, $0.23\%$) & $4.88 \pm 0.76$ & $0.027$ & $49.0$ & $+0.0265$ & $\mathbf{16}$ \\
    LoRA ($r{=}16$, $0.90\%$) & $\mathbf{4.53 \pm 0.75}$ & $0.085$ & $90.2^\dagger$ & $+0.0241$ & $65$ \\
    LoRA ($r{=}64$, $3.62\%$) & $4.62 \pm 0.73$ & $0.043$ & $91.4^\dagger$ & $+0.0246$ & $260$ \\
    Full Fine-Tuning ($100\%$) & $4.96 \pm 0.95$ & ref. & $\mathbf{42.0}$ & $+0.0403$ & $7{,}186$ \\
    \midrule
    Deletion ($\alpha{\le}1000$, $0.63\%$) & $5.13 \pm 0.95$ & $\mathbf{0.0025}$ & $42.2$ & $\mathbf{+0.0050}$ & $33.0$ ($218\times$) \\
    \textbf{Deletion ($\alpha{\le}300$, $0.93\%$)} & $5.34 \pm 0.99$ & $0.0120$ & $42.3$ & $+0.0068$ & $40.8$ ($176\times$) \\
    \bottomrule
    \multicolumn{6}{@{}l}{\footnotesize Median CEM wall-time/ep on $2$ A100 GPUs ($^\dagger$$1$ A100 GPU).}
  \end{tabular}
\end{table}

\section{Related Work}\label{sec:related}

\paragraph{World Models and Visual MPC in Robotics.}
Planning in learned dynamics models enables manipulation without task-specific rewards, evolving from pixel-level visual foresight~\citep{ebert2018visual} to compact latent-space CEM planning in PlaNet~\citep{hafner2019planet}, scalable imagination-based world-model control in the Dreamer family~\citep{hafner2020dreamer,hafner2025dreamerv3}, and decoder-free multi-task latent trajectory optimization in TD-MPC2~\citep{hansen2024tdmpc2}. More recently, DINO-WM~\citep{zhou2025dinowm} demonstrated zero-shot visual planning by training action-conditioned dynamics directly over frozen pretrained DINOv2 spatial patch features~\citep{oquab2024dinov2}. Extending video JEPA~\citep{bardes2024vjepa} to control, V-JEPA~2~\citep{assran2025vjepa2} pairs a frozen self-supervised video encoder with an action-conditioned predictor, V-JEPA~2.1~\citep{murlabadia2026vjepa2_1} upgrades the frozen backbone with dense visual features, and RoboJEPA~\citep{robojepa2026} scales the predictor up to $8\text{B}$ parameters on multi-embodiment corpora including DROID~\citep{khazatsky2024droid}. We study how such predictors adapt across camera and kinematic shifts (LIBERO~\citep{liu2023libero}) without eroding real-world physical priors.

\paragraph{Parameter-Efficient Adaptation and Forgetting.}
Full fine-tuning overwrites pretrained parameters, motivating regularizers such as EWC~\citep{kirkpatrick2017overcoming}, $\text{L}^2$-SP~\citep{xuhong2018explicit}, weight-space ensembling (WiSE-FT~\citep{wortsman2022wiseft}), and sparse additive Diff Pruning~\citep{guo2021diffpruning}. In robotics and VLA post-training, including OpenVLA~\citep{kim2024openvla}, open-source recipes for $\pi_0$~\citep{black2024pi0}, and continual adapters like TAIL~\citep{liu2024tail}, LoRA~\citep{hu2022lora} is the default choice. While low-rank updates forget less than FFT in LLMs at the cost of target plasticity~\citep{biderman2024lora}, in continuous world models even parameter-matched LoRA ($r{=}16$) drifts on $15$-step rollouts and forgets $3.3$--$4.8\times$ more on DROID-100 than weight deletion.

\paragraph{Subnetwork Selection and Deletion Tuning.}
Following the Lottery Ticket Hypothesis~\citep{frankle2019lottery} and intrinsic-dimension scaling~\citep{aghajanyan2021intrinsic}, supermask methods~\citep{zhou2019deconstructing,ramanujan2020hidden} isolated capable subnetworks in random networks, while PackNet~\citep{mallya2018packnet}, Piggyback~\citep{mallya2018piggyback}, and~\citet{zhao2020masking} learned task masks over pretrained backbones. Building on Wanda~\citep{sun2024wanda} and LLM \emph{Deletion Tuning}~\citep{lu2026deletion}, we extend binary deletion to continuous action-conditioned world models and closed-loop MPC, uncovering inverse sparsity scaling, late-block concentration, and multi-step rollout stability.

\section{Limitations}\label{sec:limitations}

Our experiments do not fully disentangle the effect of binary weight zeroing from related design choices such as restricting adaptation to MLP up-projections or the sparsity prior, and training dense FP32 gate logits requires more memory than LoRA ($35.0\,\text{GiB}$ vs.\ $15.0\,\text{GiB}$ at $4\text{B}$). In $1.0\,\text{s}$ horizon-$1$ CEM reach, all adapted $4\text{B}$ predictors cluster near the step-budget floor ($4.5$--$5.3\,\text{cm}$), while $15\times 20$ third-person tokenization limits fixed-cadence pick-and-place completion ($0$--$16\%$ vs.\ $80\%$ Oracle) without wrist cameras or jaw feedback; longer-horizon ($H > 1$) CEM MPC is needed to translate Deletion's $14.0\%$ $15$-step rollout gain into higher task success. Finally, adaptation is evaluated in simulation while source-domain retention is probed offline on $40$ public DROID RLDS trajectories ($1.25\,\text{Hz}$, fixed primary camera embedding, overlapping pretraining); held-out DROID splits and physical Franka trials remain key next steps.

\section{Conclusion}\label{sec:conclusion}

We demonstrate that one can deploy Deletion Tuning to adapt a pretrained robot world model by zeroing only a sparse subset of its weights. Across RoboJEPA predictor scales from 300M to 4B a
purely subtractive method converges to full fine-tuning with model size while fewer and fewer deletions are needed. Because no weights are modified, a far greater share of the source domain capabilities survive when compared to FFT or parameter-matched LoRA, whilst
long-horizon rollouts in the target domain are actually more accurate than FFT's. In closed-loop MuJoCo CEM reaching, $4\text{B}$ Deletion Tuning matches FFT within $\pm 1.0\,\text{cm}$ paired equivalence. Interestingly, deleted weights concentrate in later predictor blocks, where independent seeds converge on overlapping subnetworks. Once learned, masks are folded into the frozen backbone enabling inference at no additional
cost, and enable storing each task using only tens of megabytes. Overall, our findings lend credence to the view that sufficiently rich world models already encode the physical priors needed for domain and task transfer, and that in fact task adaptation may simply be a matter of inhibiting the weights that interfere.

\clearpage
\bibliographystyle{unsrtnat}
\bibliography{references}

\clearpage
\appendix
\makeatletter\setlength{\@fptop}{0pt}\setlength{\@fpsep}{24pt}\setlength{\@fpbot}{0pt plus 1fil}\makeatother
\section{Architecture Details and Additional Results}\label{app:full_tables}

\begin{table}[!htbp]
\centering
\caption{\textbf{RoboJEPA predictor architectures across scales.} Attention transitions from standard MHA at $300\text{M}$ to GQA at $1\text{B}$--$4\text{B}$. The MLP up-projections across all $L$ blocks are the target maskable parameters; deleted fractions are in Table~\ref{tab:app_budgets}.}
\label{tab:arch}
\small
\setlength{\tabcolsep}{7pt}
\begin{tabular}{@{}lccccc@{}}
\toprule
\textbf{Scale} & \textbf{Total Params} & \textbf{Depth $L$} & \textbf{Width $d$} & \textbf{Attn (Q/KV)} & \textbf{MLP Up-Proj.\ (\% Total)} \\
\midrule
300M & $0.309\text{B}$ & $24$ & $1024$ & MHA ($8/8$) & $100.7\text{M}$ ($32.6\%$) \\
1B & $1.018\text{B}$ & $40$ & $1536$ & GQA ($12/4$) & $377.5\text{M}$ ($37.1\%$) \\
2B & $1.860\text{B}$ & $40$ & $2048$ & GQA ($16/8$) & $671.1\text{M}$ ($36.1\%$) \\
4B & $3.767\text{B}$ & $52$ & $2560$ & GQA ($20/10$) & $1{,}363.1\text{M}$ ($36.2\%$) \\
\bottomrule
\end{tabular}
\end{table}

\begin{table}[!htbp]
\centering
\caption{\textbf{Additional metrics for the runs in Table~\ref{tab:main_scaling}.} Share of the Zero-Shot-to-FFT gain recovered (\%) and $15$-step ($12.0\,\text{s}$) \textsc{DROID-100} rollout L1 ($\times 10^{-2}$, $112$ clips) regenerated directly from the exact Table~\ref{tab:main_scaling} seed runs. $^\dagger$Single seed (\%~FFT gain computed against the $3$-seed FFT mean; against the same-seed FFT run alone at $4\text{B}$, LoRA~$r{=}16$, LoRA~$r{=}64$, and Deletion~$\alpha{\le}1000$ recover $97.6\%$, $99.7\%$, and $92.9\%$, respectively). Bold and underline in both blocks follow Table~\ref{tab:main_scaling}.}
\label{tab:app_metrics}
\small
\setlength{\tabcolsep}{5pt}
\begin{tabular}{@{}l cccc @{\hskip 14pt} cccc@{}}
\toprule
 & \multicolumn{4}{c}{\textbf{\% FFT gain $\uparrow$}} & \multicolumn{4}{c}{\textbf{$15$-step \textsc{DROID-100} L1 $\downarrow$}} \\
\cmidrule(r){2-5}\cmidrule{6-9}
\textbf{Method} & 300M & 1B & 2B & 4B & 300M & 1B & 2B & 4B \\
\midrule
\multicolumn{9}{@{}l}{\textbf{\textsc{LIBERO-Spatial}}} \\
\midrule
Zero-Shot & $0.0$ & $0.0$ & $0.0$ & $0.0$ & $23.68$ & $21.05$ & $20.91$ & $19.54$ \\
Random Delete & $-3.3$ & $-8.7$ & $-4.1$ & $3.7$ & $24.83$ & $21.90$ & $21.46$ & $19.73$ \\
\midrule
LoRA $r{=}4$ & $48.8$ & $79.9$ & $89.6$ & $94.1$ & $30.23$ & $26.22$ & $25.33$ & $25.76$ \\
LoRA $r{=}16^\dagger$ & --- & --- & --- & \underline{$99.1$} & --- & --- & --- & $25.70$ \\
LoRA $r{=}64^\dagger$ & --- & --- & --- & $\mathbf{101.2}$ & --- & --- & --- & $25.79$ \\
Full Fine-Tuning & $\mathbf{100}$ & $\mathbf{100}$ & $\mathbf{100}$ & $100$ & $50.08$ & $28.11$ & $31.76$ & $30.98$ \\
\midrule
Deletion $\alpha{\le}1000^\dagger$ & $50.7$ & $78.7$ & $86.9$ & $94.3$ & $\mathbf{26.70}$ & $\mathbf{24.23}$ & $\mathbf{23.71}$ & $\mathbf{21.65}$ \\
\textbf{Deletion $\alpha{\le}300$} & \underline{$54.9$} & \underline{$85.5$} & \underline{$94.1$} & $98.5$ & \underline{$27.73$} & \underline{$25.39$} & \underline{$24.64$} & \underline{$22.74$} \\
\midrule
\multicolumn{9}{@{}l}{\textbf{\textsc{LIBERO-Goal}} (single seed)} \\
\midrule
Zero-Shot & $0.0$ & $0.0$ & $0.0$ & $0.0$ & $23.68$ & $21.05$ & $20.91$ & $19.54$ \\
LoRA $r{=}4$ & $41.4$ & $72.9$ & $88.7$ & $93.8$ & $30.33$ & $26.31$ & $25.07$ & $24.21$ \\
Full Fine-Tuning & $\mathbf{100}$ & $\mathbf{100}$ & $\mathbf{100}$ & $\mathbf{100}$ & $49.34$ & $35.90$ & $32.20$ & $25.59$ \\
\textbf{Deletion $\alpha{\le}300$} & \underline{$47.8$} & \underline{$77.7$} & \underline{$92.7$} & \underline{$96.7$} & $\mathbf{26.46}$ & $\mathbf{24.60}$ & $\mathbf{24.37}$ & $\mathbf{22.14}$ \\
\midrule
\multicolumn{9}{@{}l}{\textbf{\textsc{LIBERO-10}} (single seed)} \\
\midrule
Zero-Shot & $0.0$ & $0.0$ & $0.0$ & $0.0$ & $23.68$ & $21.05$ & $20.91$ & $19.54$ \\
LoRA $r{=}4$ & $60.2$ & $70.6$ & $90.0$ & $94.2$ & $27.75$ & $27.70$ & $24.23$ & $23.63$ \\
Full Fine-Tuning & $\mathbf{100}$ & $\mathbf{100}$ & $\mathbf{100}$ & $\mathbf{100}$ & $33.24$ & $27.01$ & $25.77$ & $24.80$ \\
\textbf{Deletion $\alpha{\le}300$} & \underline{$65.8$} & \underline{$89.1$} & \underline{$97.4$} & \underline{$98.5$} & $\mathbf{26.29}$ & $\mathbf{24.85}$ & $\mathbf{23.03}$ & $\mathbf{21.28}$ \\
\bottomrule
\end{tabular}
\end{table}

\begin{table}[!htbp]
\centering
\caption{\textbf{Parameter budgets and checkpoint sizes.} Weights modified (LoRA, FFT) or deleted (Deletion, Random Delete) as a share of all predictor parameters and of the MLP up-projections, and per-task checkpoint size. \textsc{Spatial}: means of $3$ seeds; $^\dagger$single seed. Random Delete uses per-seed random masks matched to $\alpha \le 1000$ ($1$ seed) and $\alpha \le 300$ ($2$ seeds).}
\label{tab:app_budgets}
\resizebox{\textwidth}{!}{%
\small
\setlength{\tabcolsep}{3pt}%
\begin{tabular}{@{}l cccc @{\hskip 10pt} cccc @{\hskip 10pt} cccc@{}}
\toprule
 & \multicolumn{4}{c}{\textbf{\% of all parameters}} & \multicolumn{4}{c}{\textbf{\% of MLP up-projections}} & \multicolumn{4}{c}{\textbf{Checkpoint (MiB)}} \\
\cmidrule(r){2-5}\cmidrule(r){6-9}\cmidrule{10-13}
\textbf{Method} & 300M & 1B & 2B & 4B & 300M & 1B & 2B & 4B & 300M & 1B & 2B & 4B \\
\midrule
\multicolumn{13}{@{}l}{\textbf{\textsc{LIBERO-Spatial}}} \\
\midrule
Random Delete & $1.57$ & $1.27$ & $1.09$ & $0.84$ & $4.82$ & $3.41$ & $3.02$ & $2.33$ & $4.38$ & $13.49$ & $22.47$ & $39.15$ \\
\midrule
LoRA $r{=}4$ & $0.51$ & $0.38$ & $0.28$ & $0.23$ & --- & --- & --- & --- & $3.00$ & $7.34$ & $10.00$ & $16.25$ \\
LoRA $r{=}16^\dagger$ & --- & --- & --- & $0.90$ & --- & --- & --- & --- & --- & --- & --- & $65.00$ \\
LoRA $r{=}64^\dagger$ & --- & --- & --- & $3.62$ & --- & --- & --- & --- & --- & --- & --- & $260.00$ \\
Full Fine-Tuning & $100$ & $100$ & $100$ & $100$ & --- & --- & --- & --- & $589.8$ & $1{,}941.1$ & $3{,}548.1$ & $7{,}185.7$ \\
\midrule
Deletion $\alpha{\le}1000^\dagger$ & $1.19$ & $0.94$ & $0.81$ & $0.63$ & $3.66$ & $2.54$ & $2.25$ & $1.75$ & $3.78$ & $11.42$ & $18.95$ & $33.00$ \\
\textbf{Deletion $\alpha{\le}300$} & $1.77$ & $1.42$ & $1.22$ & $0.94$ & $5.44$ & $3.84$ & $3.39$ & $2.61$ & $4.69$ & $14.36$ & $23.80$ & $41.20$ \\
\midrule
\multicolumn{13}{@{}l}{\textbf{\textsc{LIBERO-Goal}} (single seed)} \\
\midrule
\textbf{Deletion $\alpha{\le}300$} & $1.41$ & $1.35$ & $1.18$ & $0.93$ & $4.32$ & $3.63$ & $3.28$ & $2.56$ & $4.07$ & $13.93$ & $23.40$ & $41.07$ \\
\midrule
\multicolumn{13}{@{}l}{\textbf{\textsc{LIBERO-10}} (single seed)} \\
\midrule
\textbf{Deletion $\alpha{\le}300$} & $1.18$ & $1.29$ & $0.74$ & $0.56$ & $3.64$ & $3.48$ & $2.04$ & $1.54$ & $3.71$ & $13.71$ & $17.22$ & $29.09$ \\
\bottomrule
\end{tabular}%
}
\end{table}

\begin{table}[!htbp]
\centering
\caption{\textbf{Per-seed ranges $[\min, \max]$ for the $3$-seed runs on \textsc{LIBERO-Spatial}.} Means are in Table~\ref{tab:main_scaling} (test L1) and Table~\ref{tab:app_budgets} (weights deleted).}
\label{tab:app_seeds}\label{tab:main_scaling_full}
\small
\setlength{\tabcolsep}{8pt}
\begin{tabular}{@{}lcccc@{}}
\toprule
\textbf{Method} & 300M & 1B & 2B & 4B \\
\midrule
\multicolumn{5}{@{}l}{\textbf{Test L1, $2$-step ($\times 10^{-2}$)}} \\
\midrule
Random Delete & $[13.81, 14.00]$ & $[10.95, 11.17]$ & $[10.66, 10.79]$ & $[12.75, 12.85]$ \\
LoRA $r{=}4$ & $[10.32, 10.42]$ & $[6.90, 6.93]$ & $[6.10, 6.14]$ & $[5.89, 5.92]$ \\
Full Fine-Tuning & $[6.82, 7.00]$ & $[5.95, 5.98]$ & $[5.54, 5.69]$ & $[5.34, 5.63]$ \\
\textbf{Deletion $\alpha{\le}300$} & $[9.96, 9.97]$ & $[6.65, 6.65]$ & $[5.89, 5.92]$ & $[5.57, 5.58]$ \\
\midrule
\multicolumn{5}{@{}l}{\textbf{Weights deleted (\% of all parameters)}} \\
\midrule
Random Delete & $[1.19, 1.79]$ & $[0.94, 1.45]$ & $[0.81, 1.24]$ & $[0.63, 0.96]$ \\
\textbf{Deletion $\alpha{\le}300$} & $[1.73, 1.79]$ & $[1.41, 1.45]$ & $[1.22, 1.24]$ & $[0.93, 0.96]$ \\
\bottomrule
\end{tabular}
\end{table}

\begin{figure*}[!htbp]
  \centering
  \includegraphics[width=\textwidth]{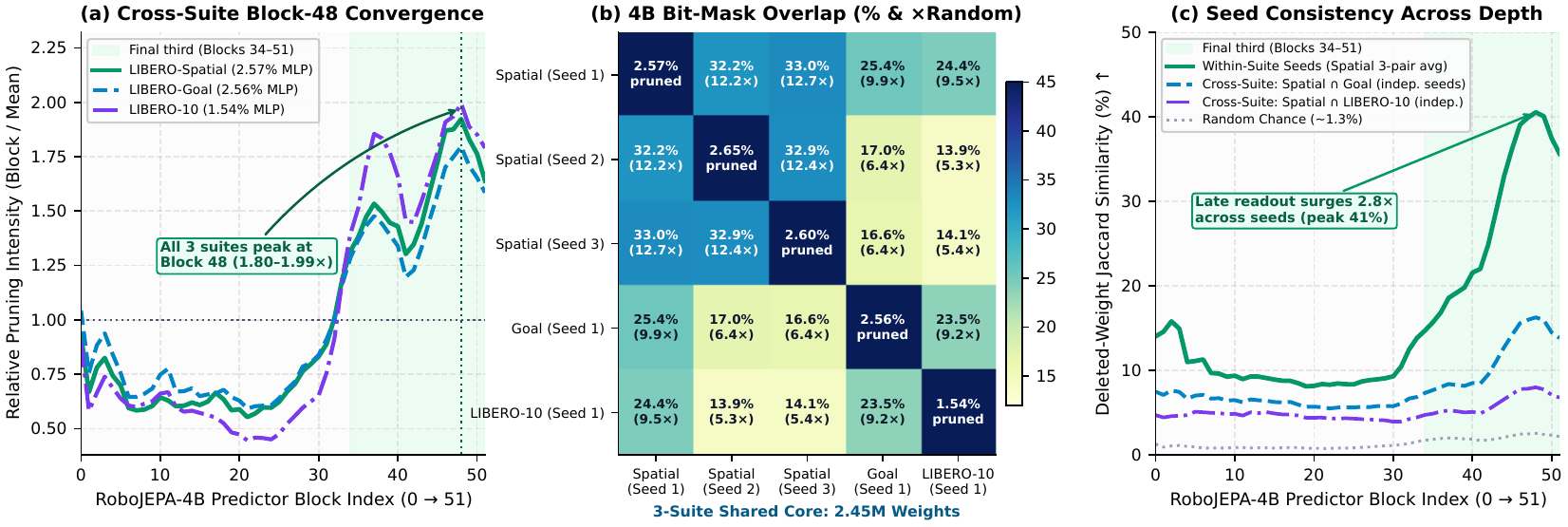}
  \caption{\textbf{Multi-seed and cross-suite hard-mask convergence on \textsc{RoboJEPA-4B} ($\alpha \le 300$).}
  \textbf{(a)}~Per-block relative pruning intensity across all three \textsc{LIBERO} suites (one seed each); all three peak in Block~$48$.
  \textbf{(b)}~Pairwise deleted-weight overlap ($|A \cap B|/\min(|A|,|B|)$) and enrichment over random chance across $3$ \textsc{LIBERO-Spatial} seeds, \textsc{LIBERO-Goal}, and \textsc{LIBERO-10}.
  \textbf{(c)}~Per-block deleted-weight Jaccard similarity ($|A \cap B| / |A \cup B|$)
 across predictor depth.}
  \label{fig:mask_overlap}
\end{figure*}

\end{document}